\documentclass[10pt]{article} 
\usepackage[preprint]{tmlr}

\newcommand{\mb}[1]{\mathbb{#1}}
\newcommand{\mbr}{\mb{R}}
\newcommand{\minimize}[1]{\underset{#1}{\mathrm{minimize}}}
\newcommand{\argmin}[1]{\underset{#1}{\mathrm{argmin}}}

\usepackage{amsmath,amssymb,amsfonts,amsthm,algorithm,multirow,makecell}
\usepackage{algpseudocodex}
\usepackage{graphicx, bm}
\usepackage{textcomp}
\usepackage{xcolor}
\usepackage{booktabs, multirow}
\usepackage{hyperref}
\usepackage{url}
\usepackage{threeparttable}

\theoremstyle{plain}
\newtheorem{thm}{Theorem}
\newtheorem*{thm*}{Theorem}
\newtheorem{lem}{Lemma}
\newtheorem{prp}{Proposition}
\newtheorem{cor}{Corollary}
\newtheorem{asm}{Assumption}

\theoremstyle{definition}

\theoremstyle{remark}

\DeclareMathOperator{\dist}{dist}
\newcommand{\blkdiag}{\operatorname{blkdiag}}

\title{An Accelerated and Parallelized Algorithm for \\ Generalized Piecewise-Constant Additive Models}

\author{\name Yuma Takeda \email utyuma013@g.ecc.u-tokyo.ac.jp \\
      \addr The University of Tokyo
      \AND
      \name Shin Matsushima \email smatsus@graco.c.u-tokyo.ac.jp \\
      \addr The University of Tokyo}

\def\month{MM}  
\def\year{YYYY} 
\def\openreview{\url{https://openreview.net/forum?id=XXXX}} 

\begin{document}

\maketitle

\begin{abstract}
    Generalized piecewise-constant additive models (GPCAMs) represent component effects as piecewise-constant functions and can capture discontinuities that spline-based models struggle with, in both regression and classification. For general smooth convex losses, backfitting updates one component at a time, with the cost of each update depending on the loss. Under independent uniform block selection, $O(1/\epsilon)$ block updates suffice to reduce the expected objective gap to at most $\epsilon$. Existing parallel alternatives lack explicit convergence rates, leaving the time required to reach a prescribed accuracy uncharacterized in this general setting.
    We develop a parallel algorithm for training GPCAMs based on APPROX~\citep{fercoq2015}, which uses Nesterov's acceleration to improve the iteration bound to $O(1/\sqrt{\epsilon})$ while updating multiple components in parallel. For any smooth convex loss, the algorithm utilizes the same weighted fused-lasso solver for all blocks. By exploiting the additive structure of GPCAMs, we update $\tau$ blocks per iteration in $O(n)$ parallel time, where $n$ is the sample size. For models with $d$ components, the resulting optimization loop attains an $\epsilon$-suboptimal solution in expectation within $O(nd/\sqrt{\tau\epsilon})$ parallel time. We further establish local quadratic growth for squared loss and for logistic loss when both classes are present, which, combined with restart schemes~\citep{fercoq2020}, yields stronger iteration bounds. In experiments, each of APPROX and its restarted variants reached a common target suboptimality sooner than the best competing baseline on at least seven of eight datasets.
\end{abstract}

\section{Introduction}
\label{sec:introduction}
Additive models are widely recognized for their flexibility and interpretability~\citep{hastie1986,wood2006}. 
Among them, piecewise-constant additive models (PCAMs) play a key role by capturing abrupt changes in the response that smooth-function models struggle to represent. This property enables PCAMs to extract meaningful insights from data, as demonstrated by several studies~\citep{bottomley2011,caruana2015}.  
Generalized PCAMs (GPCAMs) retain the interpretability and discontinuity-modeling ability of PCAMs and also support classification~\citep{lou2012,nori2019}.

A key advantage of GPCAMs is that their training can be formulated as a convex optimization problem, in which we can employ efficient algorithms with global convergence guarantees.
Despite their advantages, it remains challenging to train GPCAMs efficiently on large-scale datasets.
Backfitting~\citep{wood2006} updates one component at a time, which limits parallelization. For losses other than squared loss, even a single component update can be expensive.
The Alternating Direction Method of Multipliers (ADMM)~\citep{boyd2010,chu2013,sadhanala2019} permits parallel updates and applies to both regression and classification. However, its iteration complexity is not characterized for this problem setting, making it difficult to anticipate its behavior in terms of convergence. Most recently, FAST~\citep{liu2024} substantially reduced computational cost through parallelized greedy block selection and represents a state-of-the-art method in optimization-based PCAM training. Nevertheless, FAST does not provide an explicit convergence rate and is restricted to regression settings.
These limitations motivate a parallel algorithm for GPCAMs with a bound on training time. Such a bound requires control of both the number of iterations and the cost per iteration.

In this study, we develop an efficient method for training GPCAMs on large-scale datasets by introducing Nesterov's acceleration~\citep{nesterov1983} while retaining parallelizability. To capitalize on both acceleration and parallelizability, we build on APPROX~\citep{fercoq2015}, an accelerated and parallel block-coordinate descent method with proximal block updates. 
Applying APPROX to GPCAMs does not itself ensure low overall computational cost. This also requires efficient implementations of gradient evaluation and block-proximal updates that exploit the structure of the GPCAM objective.
We maintain the prediction in aggregate form to avoid recomputing it from all components and solve the selected block-proximal subproblems in parallel.

Consequently, our implementation of APPROX reduces the expected objective gap to at most $\epsilon$ in $O(nd/\sqrt{\tau\epsilon})$ parallel time for the optimization loop (Table~\ref{tab:algorithm_comparison}), where $n$ is the sample size, $d$ is the number of components and $\tau$ is the number of parallel block updates. For smooth convex losses, acceleration improves the dependence of the iteration bound on $\epsilon$ from $O(1/\epsilon)$ for backfitting with independent uniform block selection~\citep{richtarik2014,hong2017} to $O(1/\sqrt{\epsilon})$. For squared loss and for logistic loss when both classes are present, we exploit local quadratic growth to obtain stronger bounds through restart~\citep{fercoq2020}.

In summary, our main contributions are as follows:
\begin{itemize}
    \item We implement a version of APPROX tailored to GPCAMs by maintaining aggregate predictions and solving weighted fused-lasso subproblems in parallel. Each iteration costs $O(n)$ parallel time on $\tau$ threads, yielding a parallel time complexity of $O(nd/\sqrt{\tau\epsilon})$.
    \item We prove that the GPCAM objective satisfies local quadratic growth for squared loss and for logistic loss when both classes are present. We use this property to establish an $O(\log(1/\epsilon))$ iteration bound for periodic restart with a suitable period and an $O(\log(1/\epsilon)\log\log(1/\epsilon))$ bound for variable restart.
    \item We empirically demonstrate the practical advantages of our method. Each of the three APPROX variants reached a common target suboptimality faster than the best competing baseline on at least seven of eight datasets, and on high-dimensional regression problems, APPROX and its variant with variable restart achieved higher test $R^2$ than the competing optimization-based methods at comparable training times.
\end{itemize}

\begin{table*}[]
    \centering
    \setlength{\tabcolsep}{4pt}
    \begin{threeparttable}
    \caption{Comparison of algorithms for GPCAMs in terms of time complexity, parallelization and support for classification.}
    \label{tab:algorithm_comparison}
    \begin{tabular}{c|c|c|c}
         & Time Complexity & Parallelization & Classification\\
    \hline
    Backfitting & not available & $\times$ & $\triangle$\tnote{1} \\
    FAST     & not available & $\checkmark$ & $\times$\\
    ADMM    & not available & $\checkmark$ & $\checkmark$\\
    APPROX\tnote{2} & $O(nd/\sqrt{\tau\epsilon})$ & $\checkmark$ & $\checkmark$ \\
    R-APPROX (P)\tnote{2}\hspace{0.2em} & $O((nd/\sqrt{\tau})\log(1/\epsilon))$ & $\checkmark$ & $\checkmark$ \\
    R-APPROX (V)\tnote{2}\hspace{0.2em} & $O((nd/\sqrt{\tau})\log(1/\epsilon)\log\log(1/\epsilon))$ & $\checkmark$ & $\checkmark$
    \end{tabular}
    \begin{tablenotes}
        \item[1] Classification is possible only when the corresponding subproblem admits an efficient solver.
        \item[2] APPROX, R-APPROX (P), and R-APPROX (V) use no restart, periodic restart, and variable restart, respectively. The two restart bounds assume local quadratic growth.
    \end{tablenotes}
    \end{threeparttable}
\end{table*}

\section{Problem Setting and Existing Methods}
\label{sec:problem_setting_and_existing_methods}
We consider a setting in which $n$ pairs of observations $\{(\bm{x}_i, y_i)\}_{i=1}^n$ are given, where $\bm{x}_i \in \mbr^d$ and $y_i \in \mbr$ for regression tasks or $y_i \in \left\{+1,-1\right\}$ for binary classification tasks. 
Generalized additive models (GAMs) express the prediction function as a sum of univariate component functions $f_j: \mbr \to \mbr$, 
\[
f(\bm{x}) = \sum_{j=1}^d f_j(x_j).
\]
In regression, $f(\bm{x})$ is the predicted value, whereas in binary classification it is the logit score and the prediction is given by $\text{sgn}(f(\bm x))$.

We focus on generalized piecewise-constant additive models (GPCAMs), in which each component function $f_j$ is restricted to be piecewise constant. 
For component $j$, let $q_{1,j}<\cdots<q_{m_j,j}$ be the distinct observed inputs to $f_j$, and define $r_j(i)$ by $x_{i,j}=q_{r_j(i),j}$. We parameterize the component function by $\beta_{r,j}=f_j(q_{r,j})$, with $\bm\beta_j\in\mbr^{m_j}$ and $\bm\beta=(\bm\beta_1,\ldots,\bm\beta_d)\in\mathcal B\triangleq\prod_{j=1}^d\mbr^{m_j}$. Define the expansion map and count matrix by
\begin{equation*}
    (H_j\bm\beta_j)_i=\beta_{r_j(i),j},\qquad
    w_{r,j}=\#\{i:r_j(i)=r\},\qquad
    W_j=H_j^\top H_j=\operatorname{diag}(w_{1,j},\ldots,w_{m_j,j}).
\end{equation*}
Let $\bm b_j=H_j\bm\beta_j$ denote the values of component $j$ at the observed samples, so $f_j(x_{i,j})=\beta_{r_j(i),j}$. This assigns the same component value to all samples with the same input $x_{i,j}$.
The learning problem is
\begin{align}
    \minimize{\bm\beta\in\mathcal B}~J(\bm\beta)
    =\mathcal L\left(\sum_{j\in[d]}H_j\bm\beta_j\right)
    +\lambda\sum_{j\in[d]}\|D_j\bm\beta_j\|_1,
    \label{eq:gpcam_objective}
\end{align}
where $[d]=\{1,\ldots,d\}$ and $\mathcal L(\bm s)=\sum_{i=1}^n\ell_i(s_i)$ is the empirical loss. Each $\ell_i:\mbr\to\mbr$ is convex and $L$-smooth, with the response $y_i$ included in its definition (e.g., squared or logistic loss); we suppress the sample subscript below when convenient. Here $\lambda>0$, and $D_j$ is the first-difference operator on the ordered distinct inputs to component $j$, defined by $D_j\bm v=(v_{r+1}-v_r)_{r=1}^{m_j-1}$ for $\bm v\in\mbr^{m_j}$. 
If $m_j=1$, component $j$ contributes zero to the regularization term.  Write $\bm s=A\bm\beta$ for the prediction vector, where $A:\mathcal B\to\mbr^n$ is defined by
\begin{equation} A\bm\beta=\sum_jH_j\bm\beta_j. \label{eq:loss_linear_map}\end{equation}

Several methods have been proposed to solve this optimization problem. Backfitting is a fundamental method for training GAMs, including GPCAMs~\citep{wood2006,sadhanala2019}.
It minimizes the objective with respect to one block $\bm\beta_j$ at a time, using cyclic or randomized block selection. With independent uniform block selection, backfitting requires $O(1/\epsilon)$ block updates to attain an expected objective gap of at most $\epsilon$ under the standard convex analysis~\citep{richtarik2014,hong2017}.

Each iteration updates only one block, which limits parallelization.
Moreover, its practical runtime largely depends on how efficiently one can solve the following block subproblem:
\begin{align*}
\mathop{\mathrm{argmin}}_{\bm{\beta}_j}\ \mathcal{L} \left(H_j\bm\beta_j + \bm{\gamma} \right)+ \lambda \|D_j\bm\beta_j\|_1,\quad \bm \gamma = \sum_{r \neq j} H_r\bm\beta_r.
\end{align*}
For squared loss, maintaining the prediction vector and solving the weighted fused-lasso subproblem takes $O(n)$ time per block update~\citep{davies2001,johnson2013,kolmogorov2016}. For general smooth convex losses, the cost of exact block minimization depends on the loss-specific solver, so the iteration bound alone gives no general bound on training time.

Alternatively, ADMM-based algorithms have been proposed as a promising approach for parallelizing the optimization~\citep{boyd2010,chu2013,sadhanala2019}. These algorithms can handle convex losses provided that the auxiliary-variable subproblem
\begin{equation}
    \minimize{\bm z\in\mbr^n}\ 
    \mathcal L(d\bm z)+c\|\bm z-\bm\gamma\|_2^2
    \label{eq:admm_loss_subproblem}
\end{equation}
can be solved efficiently. Here $\bm z$ is an auxiliary variable, and $c>0$ is a constant. The vector $\bm\gamma\in\mbr^n$ is computed from the current contributions $\bm b_1,\ldots,\bm b_d$ and the ADMM dual variable, and is fixed during the update.
This subproblem has a closed-form solution for the squared loss, whereas for general loss functions, this subproblem requires another algorithm such as gradient descent.
Moreover, the iteration complexity of ADMM is not characterized, 
making it difficult to estimate the number of iterations, and thus computational time, to obtain an $\epsilon$-suboptimal solution.

FAST~\citep{liu2024} uses a Gauss--Southwell block-selection rule. At each iteration, it scores the candidate block updates and selects a block with the best score. This block-selection process can be parallelized.
Empirically, FAST can train PCAMs significantly faster than the Explainable Boosting Machine (EBM)~\citep{nori2019} on large-scale datasets. Despite these advantages, the FAST algorithm has notable limitations. 
First, while FAST is proven to converge, no explicit convergence rate has been established, making it difficult to predict how training time scales. 
Second, FAST is inherently designed for regression tasks and cannot be directly applied to classification problems. 

In summary, no existing method simultaneously offers parallelization, an explicit time complexity bound, and applicability to classification tasks.

\section{Proposed Method}
\label{sec:proposed_method}
We develop an accelerated algorithm for GPCAM training that retains parallelizability and has low per-iteration computational cost. The GPCAM objective consists of a smooth convex loss and a block-separable convex regularizer, making it amenable to proximal block-coordinate methods. We build on APPROX~\citep{fercoq2015} to incorporate Nesterov's acceleration into GPCAM training while allowing multiple blocks to be updated in parallel. At each iteration, a uniformly sampled subset of $\tau$ blocks is updated. 
Nesterov's acceleration in APPROX yields an $O(1/\sqrt{\epsilon})$ iteration complexity, improving upon the $O(1/\epsilon)$ complexity of backfitting. 
However, the iteration bound alone does not bound running time. To obtain a parallel time bound, we must also control the computational cost of each iteration.

We define the norm $\|\bm h\|_j^2\triangleq\bm h^\top W_j\bm h=\|H_j\bm h\|_2^2$ for block $j$ and the product norm $\|\bm\beta\|_W^2\triangleq\sum_j\|\bm\beta_j\|_j^2$. 
At iteration $k$, APPROX evaluates the block gradients $\partial\mathcal L(A\bm\beta)/\partial\bm\beta_j$ and solves a block-proximal subproblem of the following form for each selected block:
\begin{equation}
    \mathrm{BP}(j,\bm\gamma,c)
    =\argmin{\bm v\in\mbr^{m_j}}
    \left\{\tfrac12\|\bm v-\bm\gamma\|_j^2+c\|D_j\bm v\|_1\right\},
    \quad c>0.
    \label{eq:bp_operation}
\end{equation}
Here $\bm\gamma\in\mbr^{m_j}$ is determined by the block gradients.
Unlike the loss-dependent subproblems of backfitting and ADMM, this subproblem involves the loss only through the block gradients, so the same proximal solver applies to regression and classification. We maintain sample-level aggregate vectors to share a single prediction-gradient evaluation among the selected blocks. Each block update then aggregates that gradient over repeated values and solves a weighted fused LASSO signal approximation (FLSA) problem in $O(m_j)$ time. 
Including aggregation and maintenance of the sample-level vectors, Algorithm~\ref{alg:approx} takes $O(n)$ parallel time per iteration with the selected blocks updated in parallel under the assumptions below.

Section~\ref{subsec:computational_structure_and_implementation} specifies the scope of our computational cost analysis and presents efficient implementations of the main operations. Section~\ref{subsec:time_complexity_analysis} establishes the iteration and time complexity of the optimization loop, first without restart in Section~\ref{subsubsec:complexity_without_restart}, and then with restart in Section~\ref{subsubsec:complexity_with_restart}. 


\begin{algorithm}[t]
    \caption{APPROX for GPCAM training}
    \label{alg:approx}
    \begin{algorithmic}[1]
    \Function{\textnormal{APPROX}}{$\bm{\beta}^0, K, \tau, L, \lambda, (r_j,W_j)_j$}
        \State $\bm{z}_j^0 = \bm{\beta}_j^0,\quad \bm{u}_j^0 = \bm{0}\ \text{for}\ j \in [d]$
        \State $\bm{\zeta}^0 = \sum_j H_j\bm{z}_j^0,\ \bm{\upsilon}^0 = \bm{0} \in \mbr^n$
        \State $\theta_0 = \frac{\tau}{d}$
        \For{$k = 0,\ldots,K-1$}
            \State Sample $S_k$ uniformly at random with $|S_k| = \tau$
            \State Compute $\bm g^k = \nabla \mathcal L(\theta^2_k \bm \upsilon^k + \bm \zeta^k)$
            \For{$j \in S_k$}\Comment{$O(1)$ w.r.t. $d$ (Processed in parallel)}
                \State $\bm z_j^{k+1} = \mathrm{BP} \left(j, \left(\bm{z}_j^k - \frac{1}{d\theta_k L}W_j^{-1}H_j^\top\bm{g}^k\right), \frac{\lambda }{d\theta_k L}\right)$
                \State $\bm t_j^k = \bm z_j^{k+1} - \bm z_j^k$
                \State $\bm{u}_j^{k+1} = \bm{u}_j^{k} - \frac{1-\frac{d}{\tau}\theta_k}{\theta_k^2}\bm{t}_j^{k}$
            \EndFor
            \For{$j \notin S_k$}\Comment{Leave unchanged; no traversal or copying}
                \State $\bm{z}_j^{k+1} = \bm{z}_j^k, \quad\bm{u}_j^{k+1} = \bm{u}_j^k$
            \EndFor
            \State $\bm \Delta^k = \sum_{j \in S_k} H_j\bm t_j^k$
            \State $\bm \zeta^{k+1} = \bm \zeta^k + \bm \Delta^k,\quad \bm \upsilon^{k+1} = \bm \upsilon^k - \frac{1-\frac{d}{\tau}\theta_k}{\theta_k^2} \bm \Delta^k$
            \State $\theta_{k+1} = \frac{\sqrt{\theta_k^4 + 4\theta_k^2} - \theta_k^2}{2}$
        \EndFor
        \State \Output: $\bm\beta_j^K = \theta_{K-1}^2 \bm{u}_j^K + \bm{z}_j^K~\text{for}~j \in [d]$
    \EndFunction
    \end{algorithmic}
\end{algorithm}

\subsection{Computational Cost and Implementation}
\label{subsec:computational_structure_and_implementation}
\paragraph{Scope of the computational cost analysis}
Our analysis concerns the repeated operations within the optimization loop. Preprocessing, initialization, and output construction have the following separate costs:
\begin{itemize}
    \item \textbf{Distinct-value maps.} Sorting the observed inputs to each component takes $O(n\log n)$ time. A subsequent $O(n)$ pass constructs its distinct values $q_{r,j}$, assignments $r_j(i)$, and counts $w_{r,j}$. The stored index arrays apply $H_j$ and $H_j^\top$ in $O(n)$ time each.
    \item \textbf{Initialization.} Initializing the reduced coefficients and auxiliary blocks takes $O(M)$ work, where $M=\sum_j m_j$, and forming the initial sample-level aggregates takes $O(nd)$ work for a general initial point.
    \item \textbf{Final output.} Constructing the reduced coefficients takes $O(M)$ work. If all sample-level component contributions $H_j\bm\beta_j^K$ are also requested, their expansion takes $O(nd)$ work.
\end{itemize}
We exclude these operations and additional objective evaluations for monitoring or stopping from the optimization-loop bounds. With sufficiently many iterations, the repeated loop operations dominate the one-time preprocessing, initialization, and output costs. We assume sufficiently many threads for the selected block updates and aggregate maintenance, with $\tau\le n$, and report parallel time. Restart bounds count inner iterations; objective comparisons and state reinitialization at restart boundaries are separate operations.

\paragraph{Gradient evaluation}
Recomputing the prediction from all $d$ components at each iteration costs $O(nd)$. To avoid this cost, we introduce auxiliary blocks $\bm u_j^k,\bm z_j^k$, stored in distinct-value order. Using these blocks, we maintain the aggregates $\bm\upsilon^k=\sum_j H_j\bm u_j^k$ and $\bm\zeta^k=\sum_j H_j\bm z_j^k$ in sample order. At $\bm y^k=\theta_k^2\bm u^k+\bm z^k$, we compute the shared prediction gradient $\bm g^k=\nabla\mathcal L(\theta_k^2\bm\upsilon^k+\bm\zeta^k)$ once in $O(n)$ time. Since $A\bm\beta=\sum_j H_j\bm\beta_j$, the chain rule gives
\[
    \left.\frac{\partial\mathcal L(A\bm\beta)}{\partial\bm\beta_j}\right|_{\bm\beta=\bm y^k}
    =H_j^\top\bm g^k,\qquad j\in S_k.
\]

Only selected increments are needed to maintain the aggregates. With $\bm t_j^k=\bm z_j^{k+1}-\bm z_j^k$, the aggregate updates in Algorithm~\ref{alg:approx} use $\Delta_i^k=\sum_{j\in S_k}t_{r_j(i),j}^k$ for each sample $i$. Forming these increments takes $O(n\tau)$ total work. With $\tau$ threads partitioning the sample indices, each thread sums $\tau$ increments for at most $\lceil n/\tau\rceil$ samples, giving $O(n)$ parallel time. Unselected blocks require no traversal or copying.

\paragraph{Block proximal updates}
With the group counts $\bm w_j=(w_{r,j})_{r=1}^{m_j}$, the block-proximal operation is given by the weighted FLSA map defined in~\eqref{eq:grouped_weighted_flsa}:
\begin{equation}
    \mathrm{BP}(j,\bm\gamma,c)=\operatorname{wFLSA}(\bm\gamma,\bm w_j,c).
    \label{eq:block_proximal_flsa}
\end{equation}
Forming the input for each selected block takes $O(n)$ time, and the weighted FLSA solver takes $O(m_j)$ time (Appendix~\ref{app:flsa_grouped_feature_values}). Since $m_j\le n$, the $\tau$ block updates take $O(n\tau)$ total work and $O(n)$ parallel time.

\subsection{Time Complexity Analysis}
\label{subsec:time_complexity_analysis}

Within the scope specified in Section~\ref{subsec:computational_structure_and_implementation}, we quantify the parallel time of the optimization loop required to attain a prescribed accuracy in expected objective suboptimality with respect to a global minimizer. We first derive the complexity without restart, then analyze the improvement obtained by applying restart.

\subsubsection{Without Restart}
\label{subsubsec:complexity_without_restart}

For $k\ge1$, let $\bm\beta^k$ denote the output after $k$ iterations of Algorithm~\ref{alg:approx}, with blocks $\bm\beta_j^k=\theta_{k-1}^2\bm u_j^k+\bm z_j^k$; $\bm\beta^0$ is the initial point.

\begin{thm}[Iteration complexity of APPROX]
\label{thm:approx_iteration_complexity}
Assume that each $\ell_i$ is convex and $L$-smooth with $L>0$.
Let $\bm\beta^*$ be an optimal solution of~\eqref{eq:gpcam_objective}, and let $\bm\beta^0\in\mathcal B$ be the initial point.
At each iteration, a subset $S_k \subset [d]$ of size $\tau$, where $1\le\tau\le d$, is sampled uniformly at random, independently across iterations.
Define
\[
C \triangleq \left(1 - \frac{\tau}{d}\right)\big(J(\bm\beta^0) - J(\bm\beta^*)\big)
+ \frac{\tau L}{2} \|\bm\beta^0 - \bm\beta^*\|^2_W.
\]

Then, for any $\epsilon \in (0, C]$, the number of iterations $k$ required to achieve
\[
\mathbb{E}[J(\bm\beta^k) - J(\bm\beta^*)] \le \epsilon
\]
is given by
\[
k = O\!\left(\frac{d}{\sqrt{\tau\epsilon}}\right).
\]

\end{thm}
The proof of this theorem is deferred to Appendix~\ref{app:approx_iteration_complexity_proof}. From the discussion in Section~\ref{subsec:computational_structure_and_implementation}, each iteration takes $O(n)$ parallel time, and therefore the parallel time complexity of the optimization loop is $O(nd/\sqrt{\tau\epsilon})$.


\subsubsection{With Restart}
\label{subsubsec:complexity_with_restart}

For the squared and logistic losses, an appropriate restart scheme improves the sublinear convergence rate established in Section~\ref{subsubsec:complexity_without_restart} to linear or nearly linear, depending on the restart strategy. Restarting an accelerated method means resetting its momentum at selected iterations and using the current iterate as the starting point for a new run. We use the safeguarded restart scheme of~\citet{fercoq2020}: at the end of each prescribed interval, the output is accepted as the next starting point only if its objective value does not exceed that at the start of the interval. Otherwise, the previous starting point is retained. At each restart, Algorithm~\ref{alg:approx} is initialized at the accepted point, resetting its momentum and auxiliary variables by setting $\bm z_j^0=\bm\beta_j$. 

The convergence guarantee relies on the following local quadratic growth condition.

\begin{asm}[Local quadratic growth; cf. Assumption 1 of~\citet{fercoq2020}]\label{asm:local_quadratic_growth}
    Let $J^* = \min_{\bm\beta} J(\bm\beta)$ and $\mathcal X^* = \argmin{\bm\beta} J(\bm\beta)$. The optimal solution set $\mathcal X^*$ is nonempty, and for every initial point $\bm\beta^0$, there exists $\mu > 0$ such that
    \[
        J(\bm\beta) - J^* \ge \frac{\mu}{2}\dist(\bm\beta, \mathcal X^*)^2,\quad \forall \bm\beta \in [J \le J(\bm\beta^0)],
    \]
    where $\dist(\bm\beta,\mathcal X^*) = \inf_{\bm\beta^*\in\mathcal X^*}\|\bm\beta-\bm\beta^*\|_W$, and $[J \le J(\bm\beta^0)]$ denotes the initial sublevel set. The constant $\mu$ may depend on $\bm\beta^0$.
\end{asm}

Appendix~\ref{app:quadratic_growth} establishes this condition for our objective~\eqref{eq:gpcam_objective} with the squared loss, and with the logistic loss when the data contain both classes. The acceptance rule keeps every restart point in the initial sublevel set, so the same quadratic growth constant applies throughout the restart scheme.

Under these conditions, the following iteration complexity bound holds for periodic restart with a suitable period.

\begin{thm}[Iteration complexity of APPROX with periodic restart]
\label{thm:periodic_restart_complexity}
Suppose that the assumptions of Theorem~\ref{thm:approx_iteration_complexity} and Assumption~\ref{asm:local_quadratic_growth} hold. Fix an initial point $\bm\beta^0$ with $\Delta_0 = J(\bm\beta^0)-J^*>0$, and let $\mu>0$ satisfy the quadratic growth inequality on its sublevel set. Apply the safeguarded periodic restart scheme described above with period
\begin{equation}
    K = \left\lceil
    \frac{2d}{\tau}\left(\sqrt{2\left(1+\frac{\tau L}{\mu}\right)}-1\right)+1
    \right\rceil.
    \label{eq:periodic_restart_interval}
\end{equation}
Then, for all sufficiently small $\epsilon>0$, an accepted restart point $\widetilde{\bm\beta}$ satisfying
\[
    \mathbb E\!\left[J(\widetilde{\bm\beta})-J^*\right]\le\epsilon
\]
is obtained within
\[
    k = O\!\left(
    \frac d{\sqrt{\tau}}\,
    \log\frac{1}{\epsilon}
    \right)
\]
iterations of Algorithm~\ref{alg:approx}, where the hidden constant may depend on $L/\mu$ and the initial gap $\Delta_0$.
\end{thm}

The proof is given in Appendix~\ref{app:restart_complexity_proofs}. Here $k$ counts the total number of inner iterations, rather than the number of restart intervals. 
Compared with Theorem~\ref{thm:approx_iteration_complexity}, the periodic restart bound improves the accuracy dependence from $O(\epsilon^{-1/2})$ to $O(\log(1/\epsilon))$.

As shown in Section~\ref{subsec:computational_structure_and_implementation}, each inner iteration takes $O(n)$ parallel time. Therefore, the parallel time complexity of the optimization loop with periodic restart is $O((nd/\sqrt{\tau})\log(1/\epsilon))$, excluding objective comparisons and state reinitialization at restart boundaries. 

Setting the interval in~\eqref{eq:periodic_restart_interval} requires $\mu$ or a positive lower bound on it. When no such bound is available, the variable restart schedule of~\citet{fercoq2020} gives the following guarantee.

\begin{thm}[Iteration complexity of APPROX with variable restart]
\label{thm:variable_restart_complexity}
Suppose that the assumptions of Theorem~\ref{thm:approx_iteration_complexity} and Assumption~\ref{asm:local_quadratic_growth} hold. Fix an initial point $\bm\beta^0$ with $\Delta_0 = J(\bm\beta^0)-J^*>0$, and let $\mu>0$ satisfy the quadratic growth inequality on its sublevel set. Apply the safeguarded restart scheme described above with initial interval $K_0=\lceil d/\tau\rceil$, and subsequent intervals
\[
    K_r=2^{q_r}K_0,\qquad
    q_r=\max\{q\in\mathbb Z_{\ge0}: 2^q\text{ divides }r+1\},
    \quad r=0,1,\ldots.
\]
Then, for all sufficiently small $\epsilon>0$, an accepted restart point $\widetilde{\bm\beta}$ satisfying
\[
    \mathbb E\!\left[J(\widetilde{\bm\beta})-J^*\right]\le\epsilon
\]
is obtained within
\[
    k = O\!\left(
    \frac d{\sqrt{\tau}}\,
    \log\frac{1}{\epsilon}\,
    \log\log\frac{1}{\epsilon}
    \right)
\]
iterations of Algorithm~\ref{alg:approx}, where the hidden constant may depend on $L/\mu$ and the initial gap $\Delta_0$.
\end{thm}

The proof is given in Appendix~\ref{app:restart_complexity_proofs}. The schedule does not require knowledge of $\mu$, but variable restart incurs an additional $O(\log\log(1/\epsilon))$ factor compared with the periodic restart bound in Theorem~\ref{thm:periodic_restart_complexity}.

Multiplying the iteration bound by $O(n)$ gives a parallel time bound of $O((nd/\sqrt{\tau})\log(1/\epsilon)\log\log(1/\epsilon))$ for the optimization loop.

\section{Experiments}
\label{sec:experiments}
We assessed computational performance from three perspectives: optimization efficiency, predictive performance as a function of training time, and strong scalability. These experiments evaluated how parallelization and acceleration translate into wall-clock gains in minimizing the objective function \eqref{eq:gpcam_objective} and improving predictive performance, with comparisons against existing methods. 

All experiments employed the squared loss function for regression and the logistic loss function for classification.
They were run on a Linux server with an Intel(R) Xeon(R) Gold 6230 CPU @ 2.10 GHz (40 logical CPUs) and 370 GB of RAM. We implemented our algorithm in Python and C++ and used OpenMP for parallelization. Dataset information is provided in Appendix~\ref{subsec:datasets_and_generation}. We implemented ADMM as described in Appendix~\ref{subsec:admm_implementation}.

In all experiments, we measured wall-clock time for every method from receipt of the input feature matrix and response vector $\bm y$ to completion of model fitting. This included all preprocessing performed within the fitting procedure, such as sorting the entries of each input column.

\subsection{Optimization Efficiency}
\label{subsec:optimization_efficiency}
\begin{figure*}
    \centering
    \includegraphics[width=0.98\textwidth]{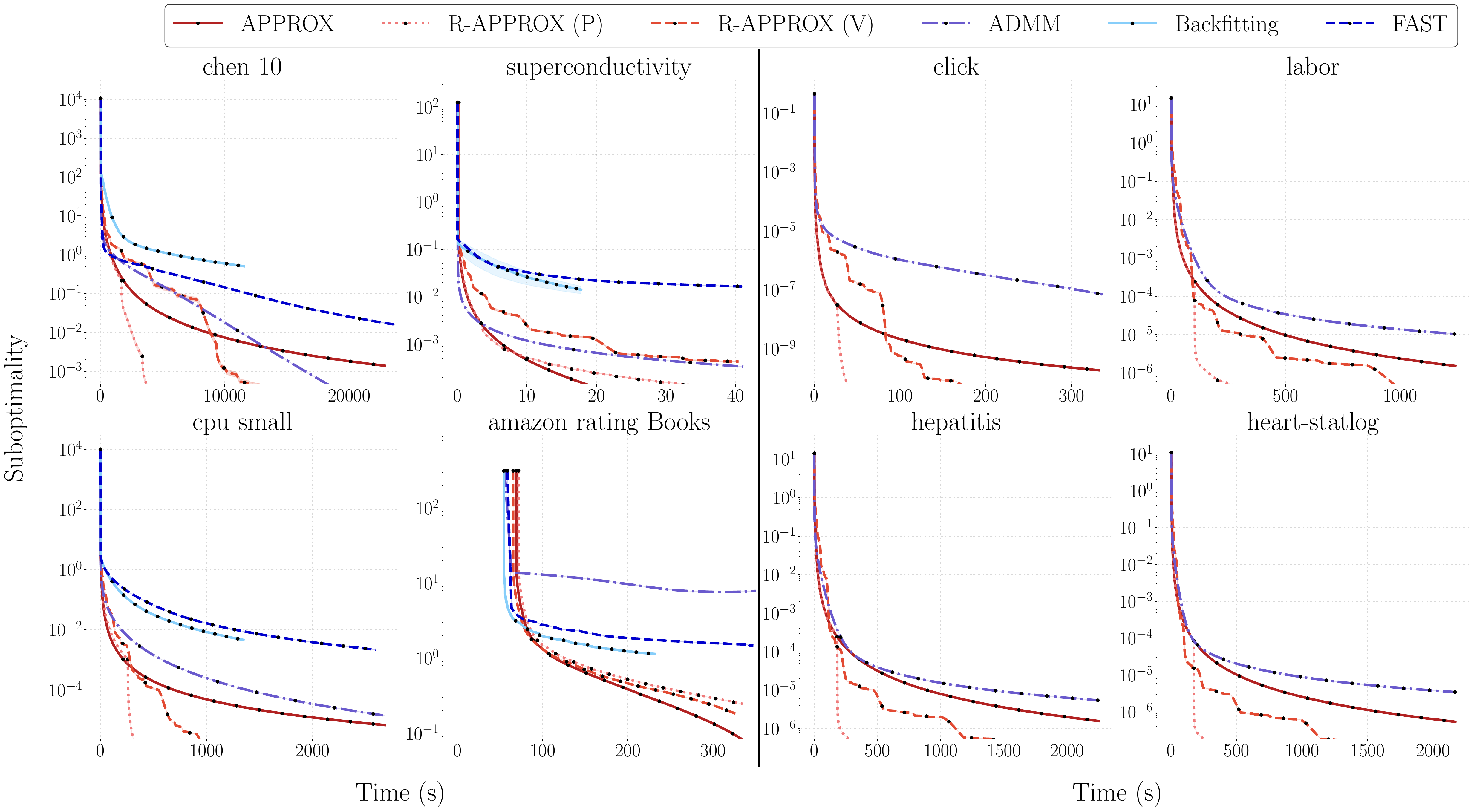}
    \caption{Relative suboptimality versus wall-clock time for APPROX without restart, APPROX with periodic restart (R-APPROX (P)), APPROX with variable restart (R-APPROX (V)), and the competing baselines. The two leftmost columns show regression datasets, and the two rightmost columns show classification datasets. Markers are placed every 4,000 iterations.}
    \label{fig:optimization_efficiency}
\end{figure*}

We evaluated three variants of APPROX for solving~\eqref{eq:gpcam_objective}: APPROX without restart (denoted by APPROX), APPROX with periodic restart (R-APPROX (P)), and APPROX with variable restart (R-APPROX (V)). We compared all three with ADMM on the regression and classification datasets and with the backfitting algorithm and FAST on the regression datasets. We used eight threads, initialized all model parameters to zero, and set $\lambda=0.1$ on every dataset. All three APPROX variants updated $\tau=8$ blocks per iteration. For R-APPROX (P), we fixed the restart period at 4{,}000 iterations on every dataset. For R-APPROX (V), we used the variable restart schedule described in Section~\ref{subsubsec:complexity_with_restart}, with initial period $K_0=\operatorname{round}(d/\tau)$.

We measured relative suboptimality as a function of elapsed wall-clock time. For each dataset, we estimated the optimal objective value by the smallest objective value attained by any of the three APPROX variants within 100{,}000 iterations. Denoting this estimate by $J_{\mathrm{ref}}$, we computed relative suboptimality as $(J-J_{\mathrm{ref}})/J_{\mathrm{ref}}$, where $J$ is the current objective value. The runs used for the wall-clock comparison were limited to 50{,}000 iterations.

To compare the methods at a common target suboptimality, we set a time budget for each dataset equal to the mean wall-clock time required for 50{,}000 iterations of APPROX. Among the competing baselines, we selected the method that attained the smallest relative suboptimality within this budget and used that value as the target for all three APPROX variants. We defined the speedup of each variant as the time taken by the selected baseline to reach the target divided by the time taken by that variant to reach it. 

Figure~\ref{fig:optimization_efficiency} shows relative suboptimality as a function of wall-clock time, and Table~\ref{tab:target_suboptimality_speedup} summarizes the corresponding time-to-target comparisons. We marked a variant as NR (not reached) if it did not reach the target within the budget. Each of the three APPROX variants reached the target faster than the best competing baseline on at least seven of the eight datasets. On \texttt{click}, both APPROX and R-APPROX (P) achieved roughly $19$-fold speedups over ADMM. Both restart schemes reduced time to target relative to APPROX on four datasets. On \texttt{superconductivity}, however, APPROX was the fastest of the three variants.

These results show that APPROX can deliver substantial wall-clock gains even without restart. In particular, on regression problems with squared loss, where both ADMM and the backfitting algorithm have efficient updates, APPROX generally reached the target sooner than the best competing baseline. Restart can yield further gains, but its benefit at a given target depends on the dataset. 

\begin{table}[t]
  \centering
  \begin{threeparttable}
  \caption{Wall-clock speedup of APPROX and R-APPROX relative to the best competing baseline at a common target suboptimality for each dataset.}
  \label{tab:target_suboptimality_speedup}
  \begin{tabular}{llrrrr}
    \toprule
    Dataset & Best baseline & Threshold & APPROX & R-APPROX (P) & R-APPROX (V) \\
    \midrule
    chen\_10              & ADMM        & $6.93 \times 10^{-5}$ & NR             & $4.89\times$        & $1.49\times$  \\
    superconductivity     & ADMM        & $3.40 \times 10^{-4}$ & $3.41\times$   & $2.70\times$   & NR            \\
    cpu\_small            & ADMM        & $1.40 \times 10^{-5}$ & $1.43\times$   & $9.75\times$   & $4.19\times$  \\
    amazon\_rating\_Books & Backfitting & $1.14 \times 10^{0}$  & $2.16\times$   & $2.00\times$   & $2.15\times$  \\
    click                 & ADMM        & $7.55 \times 10^{-8}$ & $18.52\times$  & $18.89\times$  & $4.33\times$  \\
    labor                 & ADMM        & $1.03 \times 10^{-5}$ & $2.56\times$   & $11.96\times$  & $4.11\times$ \\
    hepatitis             & ADMM        & $5.44 \times 10^{-6}$ & $1.85\times$   & $12.26\times$  & $4.36\times$ \\
    heart-statlog         & ADMM        & $3.45 \times 10^{-6}$ & $2.52\times$   & $12.45\times$  & $6.20\times$ \\
    \bottomrule
  \end{tabular}
  \end{threeparttable}
\end{table}

\subsection{Performance versus Training Time}
\label{subsec:performance_vs_training_time}
We evaluated predictive performance as a function of training time, focusing on high-dimensional datasets. Whereas ADMM and FAST perform full-dimensional computations at every iteration, APPROX updates only a fixed number of blocks. This reduces the computational cost per iteration relative to full-dimensional updates, particularly in high-dimensional regimes, and is therefore expected to yield faster improvements in predictive performance.

We used large-scale regression datasets with approximately $10^5$ samples and $10^4$ features; their specifications and generation procedures are provided in Appendix~\ref{subsec:datasets_and_generation}. We compared APPROX and R-APPROX (V) with three optimization-based baselines (ADMM, FAST, and backfitting) and three tree-based baselines (EBM, LightGBM, and XGBoost). The number of threads was set to 16 for this experiment. We randomly split each dataset into training (80\%) and test (20\%) sets and held this split fixed throughout hyperparameter tuning and final evaluation. Appendix~\ref{subsec:prediction_unseen} describes how we evaluate each component at inputs absent from the training set.

For each optimization-based method, we selected the regularization parameter $\lambda\in\{10^{-2},10^{-1},\ldots,10^{2}\}$ by five-fold cross-validation on the training set. We chose the value with the highest mean validation $R^2$ score.

To match the computational budgets across optimization-based methods, we first ran cross-validation for R-APPROX (V) and recorded its total wall-clock time across the five folds for each dataset and each candidate $\lambda$. For the same dataset and $\lambda$, APPROX, ADMM, FAST, and backfitting were each assigned a per-fold time limit equal to one fifth of this recorded time, i.e., the average per-fold time of R-APPROX (V). EBM, LightGBM, and XGBoost served as reference baselines and used default hyperparameter settings without additional tuning.

\begin{figure}[tbp]
  \centering
  \includegraphics[width=0.98\linewidth]{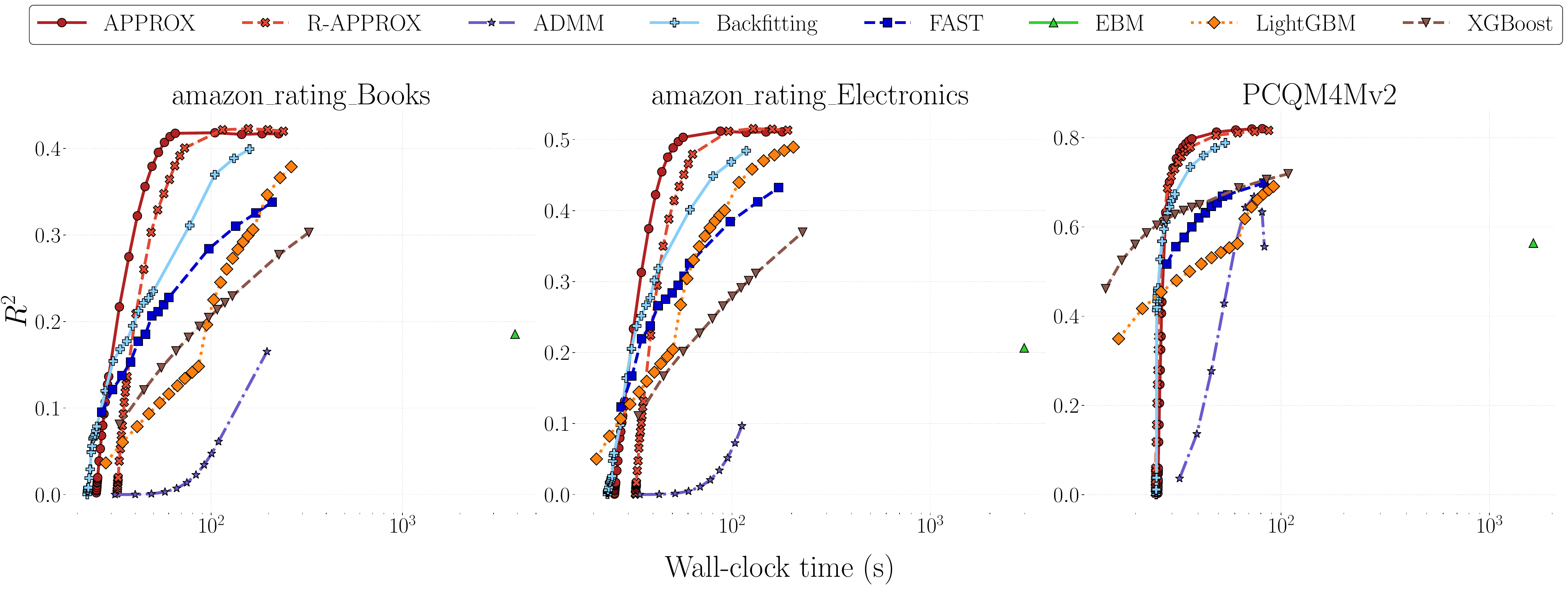}
  \caption{Predictive performance as a function of training time on high-dimensional datasets. Markers indicate iteration checkpoints on a logarithmic scale ($10, 20, \ldots, 90, 100, 200, \ldots, 900, 1000, 2000, \ldots$), up to a maximum of $50{,}000$ iterations. For EBM, only the point corresponding to 10 iterations is shown, as even 10 iterations required substantial training time.}
  \label{fig:performance_vs_training_time}
\end{figure}

Figure~\ref{fig:performance_vs_training_time} shows that APPROX and R-APPROX (V) reached a plateau in predictive performance sooner than the other methods including tree-based ones on all three datasets. Among the optimization-based methods, APPROX and R-APPROX (V) achieved better predictive performance than backfitting within the same training time, whereas ADMM and FAST performed worse than backfitting on every dataset. These results highlight the benefit of updating only a subset of blocks in high-dimensional regimes.

\subsection{Strong Scalability}
\label{subsec:strong_scalability}
Finally, we evaluated whether APPROX and its variable-restart variant, R-APPROX (V), benefit from additional threads to an extent similar to ADMM and FAST, which already exploit parallelism. We compared all four methods on the regression datasets \texttt{bates\_regr\_20} and \texttt{chen\_10}. On the classification dataset \texttt{SUSY}, we compared both APPROX variants with ADMM, since FAST is limited to regression.

For each dataset and method $m$, we measured the wall-clock time $T_m(p)$ required to perform 200 iterations using $p\in\{1,2,4,8,16\}$ threads. We computed the speedup as $S_m(p)=T_m(1)/T_m(p)$, so that each method was compared with its own single-thread execution time. For both APPROX variants, we fixed $\tau=16$ blocks per iteration across all thread counts. This design also covers the case $p<\tau$, in which each thread processes multiple selected blocks. Under the assumptions of Section~\ref{subsec:computational_structure_and_implementation}, the block computations take $O(n\lceil\tau/p\rceil)$ parallel time for $p\le\tau$, excluding parallelization overhead.

\begin{figure}[tbp]
  \centering
  \includegraphics[width=0.98\linewidth]{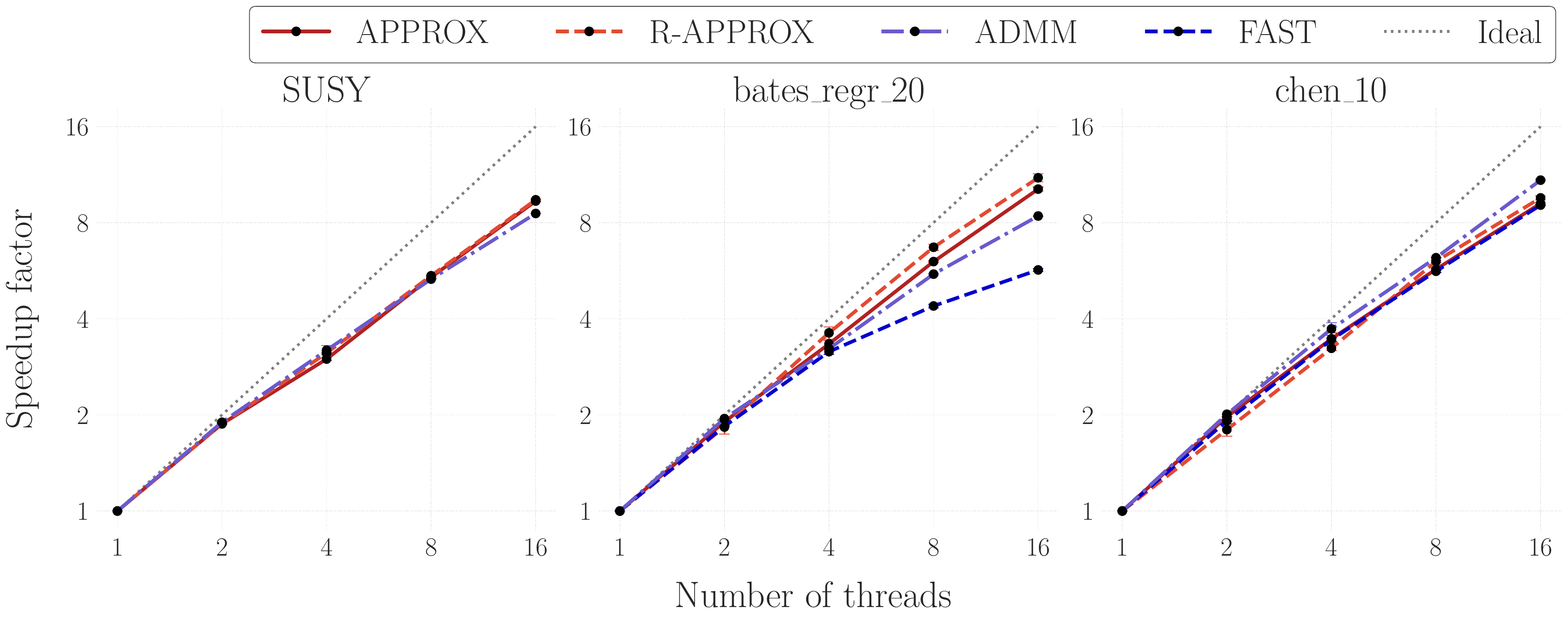}
  \caption{Strong scalability of APPROX, R-APPROX, ADMM, and FAST. Speedup is the wall-clock time for 200 iterations with one thread divided by that with $p$ threads, using a separate single-thread baseline for each method. Both APPROX variants used $\tau=16$ for all thread counts. FAST is omitted for the classification dataset \texttt{SUSY}. The dotted line indicates ideal linear scaling.}
  \label{fig:strong_scalability}
\end{figure}

Figure~\ref{fig:strong_scalability} shows that both APPROX variants achieved speedups of approximately $9$--$11$ at 16 threads across the three datasets. ADMM achieved the largest speedup on \texttt{chen\_10}, whereas both APPROX variants achieved larger speedups than FAST on \texttt{bates\_regr\_20}. Thus, although the relative speedups varied by dataset, neither APPROX variant showed a consistent disadvantage in parallel scaling relative to the existing parallel methods in these experiments.

\section{Conclusion}
\label{sec:conclusion}
We established a parallel time complexity bound for GPCAM training with smooth convex losses. Our method builds on APPROX, which combines Nesterov's acceleration with parallel block updates. By sharing a single gradient evaluation across the selected blocks and solving their proximal subproblems in parallel, our implementation keeps the parallel cost of each iteration linear in the sample size. We also established local quadratic growth for squared loss and for logistic loss when both classes are present. This yields stronger iteration bounds for both periodic and variable restart.

In our experiments, APPROX generally reached the target suboptimality sooner than the best competing baseline, even without restart. Restart further reduced the time to target on some datasets. On all three high-dimensional regression datasets, APPROX and its variable-restart variant achieved higher test $R^2$ values within the same training time and reached a plateau sooner than the competing methods. In the strong scalability experiments, both variants achieved speedupds of roughly $9-11\times$ on all three datasets when the thread count increased from one to sixteen.

\bibliography{mybibliography}
\bibliographystyle{tmlr}

\appendix
\section{Proof of Theorem~\ref{thm:approx_iteration_complexity}}
\label{app:approx_iteration_complexity_proof}
Here we prove the iteration complexity stated in Theorem~\ref{thm:approx_iteration_complexity}.
\begin{proof}
    Let 
    \[
        f(\bm\beta) \triangleq \mathcal L\left( \sum_{j \in [d]} H_j\bm\beta_j \right),\quad \psi(\bm\beta) \triangleq \lambda \sum_{j \in [d]} \left\| D_j\bm\beta_j \right\|_1,
    \]
    so that $J=f+\psi$.
    The regularizer is finite on $\mathcal B$, closed, convex, and block-separable.
    
    We verify the three conditions of Assumption 1 of~\citet{fercoq2015}: (i) convexity and differentiability, (ii) uniform sampling, and (iii) expected separable overapproximation (ESO).
    (i) Since $f(\bm\beta)=\mathcal L(A\bm\beta)$, $A$ is linear, and each $\ell_i$ is convex and differentiable, $f$ is convex and differentiable.
    
    (ii) Each block $j$ has selection probability $\tau/d$, so the sampling is uniform.

    (iii) We invoke Theorem 1(i) of~\citet{fercoq2015}. For this purpose, we first compute the block Lipschitz constant of $f$. 
    For an arbitrary block increment $\bm h\in\mbr^{m_j}$, the prediction changes from $\bm s=\sum_rH_r\bm\beta_r$ to $\bm s+H_j\bm h$. Since each $\ell_i'$ is $L$-Lipschitz, $\nabla\mathcal L$ is $L$-Lipschitz in the Euclidean norm, giving
    \[
        \mathcal L(\bm s+H_j\bm h)\le\mathcal L(\bm s)
        +\langle H_j^\top\nabla\mathcal L(\bm s),\bm h\rangle
        +\frac L2\|\bm h\|_j^2.
    \]
    Thus $f$ is block-$L$-smooth in the block norms induced by $W_j$.
    Note that $f$ depends on all the blocks and therefore, in the notation of~\citet{fercoq2015}, we have $m=1$ and $\omega_1 = d$. The preceding bound gives $L_{1j}=L$ for every block $j \in [d]$.

    Algorithm~\ref{alg:approx} samples at each iteration a subset $S_k \subset [d]$ of cardinality $\tau$, uniformly among all such subsets, independently across iterations. Let $\hat{S}$ be a random subset with the same distribution as each $S_k$. Hence the sampling is $\tau$-nice. Then, by Theorem 1(i) of~\citet{fercoq2015}, $(f, \hat{S}) \sim \text{ESO}(v)$ with the ESO parameter
    \begin{align*}
        v_j &= \left\{1 + \frac{(\omega_1 - 1)(\tau - 1)}{\max\{1, d-1\}} \right\}L_{1j} \\
        &= \tau L\quad(\forall j \in [d]).
    \end{align*}
    These observations verify Assumption 1, so Theorem 3 of~\citet{fercoq2015} is applicable to our settings. Define the constant
    \[
        C \triangleq \left( 1 - \frac{\tau}{d} \right)(J(\bm\beta^0) - J(\bm\beta^*))+ \frac{\tau L}{2}\|\bm\beta^0 - \bm\beta^*\|^2_W.
    \]
    Then, for any $0 < \epsilon \leq C$, the number of iterations sufficient to guarantee the following expected suboptimality
    \[
        \mathbb{E}[J(\bm\beta^k) - J(\bm\beta^*)] \le \epsilon
    \]
    does not exceed
    \[
        k = \left\lceil \frac{2d}{\tau}\left( \sqrt{\frac{C}{\epsilon}} -1 \right) + 1 \right\rceil.
    \]
    Noting that $C = O(\tau)$, the iteration complexity is therefore
    \[
        O\left( \frac{d}{\tau}\sqrt{\frac{C}{\epsilon}} \right) = O\left( \frac{d}{\sqrt{\tau\epsilon}} \right).
    \]
\end{proof}

\section{Quadratic Growth of the Objective Function}
\label{app:quadratic_growth}
We establish Assumption~\ref{asm:local_quadratic_growth} for the reduced objective with squared loss and with logistic loss when both classes are present. Let $A:\mathcal B\to\mbr^n$ be the prediction map in~\eqref{eq:loss_linear_map}, and let $B=\blkdiag(D_1,\ldots,D_d)$. Write
\[
    R(\bm\beta)=\lambda\|B\bm\beta\|_1,\qquad
    J(\bm\beta)=\mathcal L(A\bm\beta)+R(\bm\beta),\qquad
    J_0=J(\bm\beta^0),\quad\mathcal S_0=\{\bm\beta\in\mathcal B:J(\bm\beta)\le J_0\}.
\]
Let $W=\blkdiag(W_1,\ldots,W_d)$.
For a vector $\bm v$, define $\max(\bm v)=\max_i v_i$, $\min(\bm v)=\min_i v_i$, and $\operatorname{range}(\bm v)=\max(\bm v)-\min(\bm v)$. Then,
\begin{equation}
    \operatorname{range}(H_j\bm\beta_j)=\operatorname{range}(\bm\beta_j)
    \le\|D_j\bm\beta_j\|_1.
    \label{eq:range_total_variation_bound}
\end{equation}

\begin{prp} \label{prp:quadratic_growth_polyhedral_regularizer}
    Consider the objective function in~\eqref{eq:gpcam_objective}, and make the following assumptions.
    \begin{itemize}
    \item[\textbf{(P1)}] The optimal solution set $\mathcal X^*$ is nonempty.
    \item[\textbf{(P2)}] $\mathcal L$ is twice continuously differentiable, and there exists a constant $\sigma_0 > 0$ such that
    \[
        \nabla^2 \mathcal L(\bm u) \succeq \sigma_0 I_n\quad(\forall \bm u \in A\mathcal S_0).
    \]
    \end{itemize}
    Then, there exists $\mu > 0$ such that
    \[
        J(\bm\beta) - J^* \geq \frac\mu2\dist(\bm\beta, \mathcal X^*)^2\quad(\forall \bm\beta \in \mathcal S_0).
    \]
\end{prp}
\begin{proof}
    Since $A\mathcal S_0$ is convex, (P2) implies that $\mathcal L$ is strictly convex on $A\mathcal S_0$. Then, since $A\mathcal X^* \subset A\mathcal S_0$, the strict convexity of $\mathcal L$ implies that $A\bm\beta$ is unique over $\mathcal X^*$. Hence there exists $\bm t^* \in \mbr^n$ such that $A\bm\beta = \bm t^*$ for all $\bm\beta \in \mathcal X^*$.
    We set $r^* = J^* - \mathcal L(\bm t^*) \geq 0$ and $M_0 = J_0 - J^*$. Then, $ R(\bar{\bm\beta}) = J(\bar{\bm\beta}) - \mathcal L(A\bar{\bm\beta}) = J^* - \mathcal L(\bm t^*) = r^*$
    for every $\bar{\bm\beta} \in \mathcal X^*$.

    Moreover, for every $\bm u \in A\mathcal S_0$, the line segment $\bm w_{\rho} = \bm t^* + \rho(\bm u - \bm t^*), \rho \in [0,1]$ is contained in $A\mathcal S_0$. Taylor's theorem and (P2) therefore give
    \begin{align}
        \mathcal L(\bm u) - \mathcal L(\bm t^*) - \langle \nabla \mathcal L(\bm t^*), \bm u - \bm t^* \rangle &= \int_0^1 (1 - \rho)(\bm u - \bm t^*)^\top \nabla^2 \mathcal L(\bm w_{\rho})(\bm u - \bm t^*)d\rho \notag \\
        &\ge (\sigma_0/2)\|\bm u - \bm t^*\|^2\quad(\forall \bm u \in A\mathcal S_0). \label{eq:loss_quadratic_lower_bound}
    \end{align}
    
    Write all the vectors in $\{-1, 1\}^{M-d}$ as $\bm q_1, \ldots, \bm q_N$, where $N = 2^{M-d}$, and define the matrix $G \in \mbr^{N \times M}$ by
    \[
        \bm g_a^\top = \lambda \bm q_a^\top B,
    \]
    where $\bm g^\top_a$ denotes the $a$-th row of $G$. 
    With these vectors,
    \[
        R(\bm\beta)  = \max_{1 \leq a \leq N} \bm g^\top_a \bm\beta.
    \]
    Then it holds that
    \begin{align}\label{eq:polyhedral_optimal_set}
        \mathcal X^* = \left\{ \bm\beta \in \mathcal B \mid A\bm\beta = \bm t^*, G\bm\beta \leq r^*\mathbf{1} \right\},
    \end{align}
    where $\mathbf{1} \in \mbr^N$ denotes the all-ones vector and the inequality $G\bm\beta \leq r^*\mathbf{1}$ is taken componentwise. Indeed, if $\bar{\bm\beta} \in \mathcal X^*$, then $A\bar{\bm\beta} = \bm t^*$ and $R(\bar{\bm\beta}) = r^*$, hence $G\bar{\bm\beta} \leq r^*\mathbf{1}$. Conversely, if $A\bm\beta = \bm t^*$ and $G\bm\beta \leq r^*\mathbf{1}$, then $R(\bm\beta) = \max_{1\leq a \leq N} \bm g^\top_a \bm\beta \leq r^*$ and therefore $J(\bm\beta) \leq \mathcal L(\bm t^*) + r^* = J^*$, which implies $\bm\beta \in \mathcal X^*$.

    Let $\dist_2(\bm x,S)=\inf_{\bm z\in S}\|\bm x-\bm z\|_2$ denote the Euclidean distance from $\bm x$ to $S$.
    Applying Hoffman's error bound~\citep{hoffman1952} to~\eqref{eq:polyhedral_optimal_set} gives a constant $\kappa>0$ depending only on $A$ and $G$ such that
    \[
        \dist_2 (\bm\beta, \mathcal X^*) \leq \kappa \left( \|A\bm\beta - \bm t^*\|_2 + \|(G\bm\beta - r^*\mathbf{1})_+\|_\infty \right)\quad(\bm\beta \in \mathcal B),
    \]
    where $(\cdot)_+$ denotes the componentwise positive part, i.e., $((\bm u)_+)_i = \max (u_i, 0)$. Here we have used the fact that all norms on a finite-dimensional space are equivalent, so that the choice of the norms on the residuals only affects the value of $\kappa$. Since $\|(G\bm\beta - r^*\mathbf{1})_+\|_\infty = (\max_{a}\bm g_a^\top\bm\beta - r^*)_+ = (R(\bm\beta) - r^*)_+$, we obtain
    \begin{align}\label{eq:hoffman_error_bound}
        \dist_2 (\bm\beta, \mathcal X^*) \leq \kappa \left( \|A\bm\beta - \bm t^*\|_2 + (R(\bm\beta) - r^*)_+ \right)\quad(\bm\beta \in \mathcal B).
    \end{align}
    
    Fix $\bm\beta \in \mathcal S_0$ and set $\Delta = J(\bm\beta) - J^*$, so that $0 \le \Delta \le M_0$. We decompose $\Delta$ as
    \[
        \Delta = \underbrace{\mathcal L(A\bm\beta) - \mathcal L(\bm t^*) - \langle \nabla \mathcal L(\bm t^*), A\bm\beta - \bm t^* \rangle}_{\triangleq\, h_1(\bm\beta)}
    + \underbrace{R(\bm\beta) - r^* + \langle \nabla \mathcal L(\bm t^*), A\bm\beta - \bm t^* \rangle}_{\triangleq\, h_2(\bm\beta)}.
    \]
    Here both terms are nonnegative. Indeed, $h_1(\bm\beta) \ge (\sigma_0/2)\|A\bm\beta - \bm t^*\|_2^2 \ge 0$ by~\eqref{eq:loss_quadratic_lower_bound} with $\bm u = A\bm\beta \in A\mathcal S_0$. For $h_2(\bm\beta)$, take any $\bar{\bm\beta} \in \mathcal X^*$. The first-order condition gives $\bar{\bm v} \triangleq -A^\top\nabla \mathcal L(\bm t^*) \in \partial R(\bar{\bm\beta})$, and therefore
    \[
        R(\bm\beta) - r^* = R(\bm\beta) - R(\bar{\bm\beta}) \ge \langle \bar{\bm v}, \bm\beta - \bar{\bm\beta} \rangle = - \langle \nabla \mathcal L(\bm t^*), A(\bm\beta - \bar{\bm\beta})\rangle,
    \]
    that is, $h_2(\bm\beta) \ge 0$. Consequently, $h_1(\bm\beta) \le \Delta$ and $h_2(\bm\beta) \le \Delta$, which, with $\eta = \|\nabla \mathcal L(\bm t^*)\|_2$, yields
    \begin{align}
        \|A\bm\beta - \bm t^*\|_2 &\le \sqrt{\frac{2\Delta}{\sigma_0}},\label{eq:prediction_residual_bound}\\
        (R(\bm\beta) - r^*)_+ &= (h_2(\bm\beta) - \langle \nabla \mathcal L(\bm t^*), A\bm\beta - \bm t^*\rangle)_+ \le \Delta + \eta\sqrt{\frac{2\Delta}{\sigma_0}}.\label{eq:regularizer_residual_bound}
    \end{align}
    Here, for the last inequality we apply the Cauchy-Schwarz inequality.

    Since $0 \le \Delta \le M_0$, we have $\Delta \le \sqrt{M_0\Delta}$. Substituting~\eqref{eq:prediction_residual_bound} and~\eqref{eq:regularizer_residual_bound} into~\eqref{eq:hoffman_error_bound} gives, for every $\bm\beta \in \mathcal S_0$,
    \[
        \dist_2(\bm\beta, \mathcal X^*) \le \kappa \left\{ (1 + \eta)\sqrt{\frac{2}{\sigma_0}}+ \sqrt{M_0} \right\} \sqrt{J(\bm\beta) - J^*}.
    \]
    Since $\lambda_{\max}(W)=\max_{r,j} w_{r,j}\ge 1$ and $\dist(\bm\beta,\mathcal X^*)^2\le\lambda_{\max}(W)\dist_2(\bm\beta,\mathcal X^*)^2$, the claim holds with
    \[
        \mu = \frac{2}{\lambda_{\max}(W)\kappa^2\left\{ (1 + \eta)\sqrt{2/\sigma_0} + \sqrt{M_0} \right\}^2}
    \]
\end{proof}

In the following we verify (P1) and (P2) for the squared loss and the logistic loss. To this end, we prove the following lemma.
\begin{lem}\label{lem:bounded_predictions_existence}
    Consider the objective function in~\eqref{eq:gpcam_objective}. If $A\mathcal S_0$ is bounded, then $\mathcal X^*$ is nonempty.
\end{lem}
\begin{proof}
    Define the training-sample mean of each component by
    \[
        c_j(\bm\beta_j)=\frac1n\sum_{r=1}^{m_j}w_{r,j}\beta_{r,j},\qquad
        \mathcal H=\{\bm\beta\in\mathcal B:c_j(\bm\beta_j)=0\ (j=2,\ldots,d)\}.
    \]
    For any $\bm\beta$, the shifts
    \[
        \widetilde{\bm\beta}_1=\bm\beta_1+\left(\sum_{j=2}^dc_j(\bm\beta_j)\right)\mathbf1_{m_1},\qquad
        \widetilde{\bm\beta}_j=\bm\beta_j-c_j(\bm\beta_j)\mathbf1_{m_j}\quad(j\ge2)
    \]
    put the point in $\mathcal H$ and preserve $A\bm\beta$ and $B\bm\beta$ since $H_j\mathbf1_{m_j}=\mathbf1_n$ and $D_j\mathbf1_{m_j}=0$. Thus $\inf_{\mathcal H}J=\inf_{\mathcal B}J$. On $\mathcal H$, the map $\bm\beta\mapsto\|A\bm\beta\|_2+\|B\bm\beta\|_1$ is a norm: it is trivially a seminorm, and if both terms vanish, each component is constant, the mean constraints make all components $j\ge2$ zero, and $H_1\bm\beta_1=0$ forces the first component to vanish as well. Since $\mathcal L$ is continuous and $\overline{A\mathcal S_0}$ is compact, $\mathcal L$ has a finite lower bound $m$ on $A\mathcal S_0$. Thus $\|B\bm\beta\|_1\le (J_0-m)/\lambda$ for every $\bm\beta\in\mathcal S_0$. Boundedness of $A\mathcal S_0$ and equivalence of norms on $\mathcal H$ now imply that $\mathcal S_0\cap\mathcal H$ is bounded. The set $\mathcal S_0\cap\mathcal H$ is closed, bounded, and nonempty (it contains the shifted initial point), so $J$ attains its minimum there. This is also a global minimum since all points outside $\mathcal S_0$ have larger objective values. Hence $\mathcal X^*$ is nonempty.
\end{proof}

\begin{cor}[Squared loss]
\label{cor:squared_loss_quadratic_growth}
    For the squared loss $\ell(s_i) = (y_i - s_i)^2/2$, assumptions (P1) and (P2) hold with $\sigma_0 = 1$. Consequently, the objective function~\eqref{eq:gpcam_objective} satisfies Assumption~\ref{asm:local_quadratic_growth}.
\end{cor}
\begin{proof}
    \textbf{Condition (P1)}. For squared loss, $\|\bm y-A\bm\beta\|_2^2/2\le J_0$ bounds $A\mathcal S_0$, so Lemma~\ref{lem:bounded_predictions_existence} gives (P1).

    \textbf{Condition (P2)}. The Hessian of the loss term is $\nabla^2 \mathcal L(\bm s) = I_n$ for every $\bm s \in \mbr^n$. Therefore (P2) holds with $\sigma_0 = 1$.

    The claim now follows from Proposition~\ref{prp:quadratic_growth_polyhedral_regularizer}.
\end{proof}

Finally, we consider logistic loss when both classes are present.
\begin{cor}[Logistic loss]
\label{cor:logistic_loss_quadratic_growth}
    Let $y_i \in \{-1, +1\}$ and assume that the data contain both classes: there exist indices $i_+$ and $i_-$ such that $y_{i_+} = +1$ and $y_{i_-} = -1$.
    Then, for the logistic loss $\ell(s_i) = \log(1 + \exp(-y_i s_i))$, assumptions (P1) and (P2) hold with
    \[
        \sigma_0 = \frac{1}{2 + \exp(R_0) + \exp(-R_0)},
    \]
    where $R_0=J_0(1+1/\lambda)$.
    Consequently, the objective function~\eqref{eq:gpcam_objective} satisfies Assumption~\ref{asm:local_quadratic_growth}.
\end{cor}
\begin{proof}
    \textbf{Condition (P1)}. Let $\bm\beta \in \mathcal S_0$ and write $\bm s = A\bm\beta$.
    Since both $\mathcal L$ and $R$ are nonnegative,
    \[
        \mathcal L(\bm s) \le J(\bm\beta) \le J_0, \quad \sum_{j=1}^d \|D_j\bm\beta_j\|_1 = \frac{R(\bm\beta)}{\lambda} \le \frac{J_0}{\lambda}.
    \]
    Hence, by \eqref{eq:range_total_variation_bound},
    \begin{equation}
        \operatorname{range}(\bm s)
        \le \sum_{j=1}^d \max(\bm\beta_j) - \sum_{j=1}^d \min(\bm\beta_j)
        = \sum_{j=1}^d \operatorname{range}(\bm\beta_j)
        \le \sum_{j=1}^d \|D_j\bm\beta_j\|_1
        \le \frac{J_0}{\lambda}.
        \label{eq:prediction_range_bound}
    \end{equation}
    Since $\mathcal L(\bm s) \le J_0$ and each summand in $\mathcal L$ is nonnegative, the positive sample $i_+$ satisfies $\log(1 + \exp(-s_{i_+})) \le J_0$.
    Since $\log(1 + \exp(-s_{i_+})) \ge -s_{i_+}$, this implies $s_{i_+} \ge -J_0$.
    Similarly, the negative sample $i_-$ satisfies $\log(1 + \exp(s_{i_-})) \le J_0$, and therefore $s_{i_-} \le J_0$.
    Combining these with \eqref{eq:prediction_range_bound} yields, for every $i \in [n]$,
    \[
    s_i \ge s_{i_+} - \operatorname{range}(\bm s) \ge -J_0 - \frac{J_0}{\lambda}, \qquad
    s_i \le s_{i_-} + \operatorname{range}(\bm s) \le J_0 + \frac{J_0}{\lambda}.
    \]
    Thus $A\mathcal S_0\subseteq[-R_0,R_0]^n$, and Lemma~\ref{lem:bounded_predictions_existence} gives (P1).

    \textbf{Condition (P2)}. The loss term $\mathcal L$ is twice continuously differentiable, and since $y_i^2 = 1$, its Hessian is 
    \[
        \nabla^2 \mathcal L(\bm u) = \operatorname{diag}\left( \frac{1}{2 + \exp(u_1) + \exp(-u_1)}, \ldots, \frac{1}{2 + \exp(u_n) + \exp(-u_n)} \right).
    \]
    Each diagonal entry is an even function of $u_i$ that is decreasing in $|u_i|$.
    Hence, for every $\bm u \in [-R_0, R_0]^n$, we have $\nabla^2 \mathcal L(\bm u) \succeq \sigma_0 I_n$ with $\sigma_0 = 1/(2 + \exp(R_0) + \exp(-R_0))$.
    Since $A\mathcal S_0 \subseteq [-R_0, R_0]^n$, (P2) holds.

    The claim now follows from Proposition~\ref{prp:quadratic_growth_polyhedral_regularizer}.
\end{proof}

\section{Proofs of Theorems~\ref{thm:periodic_restart_complexity} and~\ref{thm:variable_restart_complexity}}
\label{app:restart_complexity_proofs}
We apply the restart results of~\citet{fercoq2020} with $d$ blocks. Appendix~\ref{app:approx_iteration_complexity_proof} verifies that the loss is convex and differentiable, that the regularizer is closed, convex and block-separable, and that the uniform sampling scheme satisfies the ESO condition with $v_j=\tau L$. The initial momentum parameter is $\theta_0=\tau/d$, as in Algorithm~\ref{alg:approx}. Define the $v$-weighted norm and let $\dist_v$ denote its induced distance, so that
\[
    \|\bm h\|_v^2\triangleq \sum_jv_j\|\bm h_j\|_j^2=\tau L\|\bm h\|_W^2,\qquad
    \dist_v(\bm\beta,\mathcal X^*)^2
    =\tau L\dist(\bm\beta,\mathcal X^*)^2.
\]
Thus our Assumption~\ref{asm:local_quadratic_growth} implies Assumption 1 of~\citet{fercoq2020} with the admissible weighted quadratic growth constant
\[
    \mu_v\triangleq\frac{\mu}{\tau L}.
\]
The safeguard keeps accepted points in the initial sublevel set, so the same growth constant applies in both proofs below.

\begin{proof}[Proof of Theorem~\ref{thm:periodic_restart_complexity}]
    Applying Corollary 1 of~\citet{fercoq2020} with $\theta_0=\tau/d$, quadratic growth lower bound $\mu_v$, and contraction factor $1/2$ gives the interval
    \[
        \left\lceil\frac{2}{\theta_0}
        \left(\sqrt{2(1+1/\mu_v)}-1\right)+1\right\rceil
        =K
    \]
    in~\eqref{eq:periodic_restart_interval}, and
    \[
        \mathbb E[J(\widetilde{\bm\beta}^{\,r})-J^*]
        \le 2^{-r}\Delta_0,
    \]
    where $\widetilde{\bm\beta}^{\,r}$ is the accepted point after $r$ intervals. Hence, for $0<\epsilon<\Delta_0$, at most
    \[
        k=K\left\lceil\log_2\frac{\Delta_0}{\epsilon}\right\rceil
    \]
    inner iterations suffice. Since $\tau\ge1$,
    \[
        K=O\!\left(\frac d\tau\sqrt{1+\frac{\tau L}{\mu}}\right)
        =O\!\left(\frac d{\sqrt{\tau}}\sqrt{\frac1\tau+\frac L\mu}\right)
        =O\!\left(\frac d{\sqrt{\tau}}\right),
    \]
    where the last bound hides the dependence on $L/\mu$. This proves the stated bound as $\epsilon\downarrow0$ with the problem fixed.
\end{proof}

\begin{proof}[Proof of Theorem~\ref{thm:variable_restart_complexity}]
    We apply Theorem 2 of~\citet{fercoq2020}, since our restart intervals satisfy their Assumption 3. In that theorem, $K^*$ denotes a restart length sufficient to contract the expected objective gap by a factor of $e^{-2}$. Using $\theta_0=\tau/d$ and the growth lower bound $\mu_v=\mu/(\tau L)$ in their Proposition 3, we may take
    \[
        K^*=\left\lceil\frac{2d}{\tau}
        \left(e\sqrt{1+\frac{\tau L}{\mu}}-1\right)+1\right\rceil.
    \]
    For $K_0=\lceil d/\tau\rceil$, $\max\{K_0,K^*\}=O((d/\tau)\sqrt{1+\tau L/\mu})=O(d/\sqrt{\tau})$. The inner-iteration bound in their Theorem 2, with initial gap $\delta_0=\Delta_0$ in our notation, therefore gives the claim, since $\max\{0,\lceil\log_2(K^*/K_0)\rceil\}$ is independent of $\epsilon$.
\end{proof}

\section{Weighted FLSA for Block-Proximal Updates}
\label{app:flsa_grouped_feature_values}
For ordered inputs $\bm a\in\mbr^m$, positive weights $\bm w$, and $\lambda>0$, define
\begin{equation}
    \operatorname{wFLSA}(\bm a,\bm w,\lambda)
    \triangleq\argmin{\bm v\in\mbr^m}
    \left\{
    \frac12\sum_{i=1}^{m}w_i(v_i-a_i)^2
    +\lambda\sum_{i=1}^{m-1}|v_{i+1}-v_i|
    \right\}.
    \label{eq:grouped_weighted_flsa}
\end{equation}
When $w_i=1$ for every $i$, this reduces to ordinary FLSA, for which~\citet{johnson2013} gives a linear-time algorithm.
Algorithm~\ref{alg:weighted_flsa} gives the dynamic programming algorithm of~\citet[Section~4.1]{kolmogorov2016} for this problem. Here $\operatorname{clip}(z;\ell,u)=\min\{u,\max\{\ell,z\}\}$ for $\ell\leq u$.

\begin{algorithm}[H]
    \caption{Weighted FLSA by dynamic programming}
    \label{alg:weighted_flsa}
    \begin{algorithmic}[1]
        \Require $\bm a\in\mbr^m$, $w_i>0$ for $i=1,\ldots,m$,
                 and $\lambda>0$
        \Ensure The weighted FLSA solution $\widehat{\bm v}$
        \State Initialize $\delta_1(x)=w_1(x-a_1)$
        \For{$i=1,\ldots,m-1$}
            \State Find $\ell_i$ such that $\delta_i(\ell_i)=-\lambda$
            \State Find $u_i$ such that $\delta_i(u_i)=\lambda$
            \State $\delta_{i+1}(x)=
                \operatorname{clip}(\delta_i(x);-\lambda,\lambda)
                +w_{i+1}(x-a_{i+1})$
        \EndFor
        \State Find $\widehat v_m$ such that $\delta_m(\widehat v_m)=0$
        \For{$i=m-1,m-2,\ldots,1$}
            \State $\widehat v_i=
                \operatorname{clip}(\widehat v_{i+1};\ell_i,u_i)$
        \EndFor
        \State \Return $\widehat{\bm v}=(\widehat v_1,\ldots,\widehat v_m)^\top$
    \end{algorithmic}
\end{algorithm}

\paragraph{Computational cost and practical benefit.}
The implementation of~\citet[Section~4.1]{kolmogorov2016} takes $O(m)$ time and storage. For the block update in~\eqref{eq:block_proximal_flsa}, the solver operates on the $m_j$ distinct inputs to component $j$. The assignments and counts can be precomputed, while forming the group means for a new input and explicitly expanding the solution each take $O(n)$ time. A complete sample-level call thus takes $O(n)$ time, but using $m_j$ variables can reduce solver time when these inputs repeat.

\paragraph{Application to binning.}
The same solver also applies when distinct feature values are grouped into ordered bins, as in gradient boosting~\citep{chen2016,ke2017}. Let $\bm\eta\in\mbr^n$ denote the sample-level input sorted by feature $j$. Suppose that its entries are partitioned into $B$ nonempty, contiguous bins
\[
    I_b=\{t_{b-1}+1,\ldots,t_b\},\qquad
    0=t_0<t_1<\cdots<t_B=n.
\]
Grouping samples with identical feature values is the special case in which each bin contains all observations at one distinct feature value. The boundary index set is $T=\{t_1,\ldots,t_{B-1}\}$; equivalently, binning imposes $\xi_{i+1}=\xi_i$ for every $i\in\{1,\ldots,n-1\}\setminus T$. Introduce one parameter $v_b$ for each bin, so that $\xi_i=v_b$ for $i\in I_b$, and define
\[
    w_b=|I_b|=t_b-t_{b-1},
    \qquad
    a_b=\frac{1}{w_b}\sum_{i\in I_b}\eta_i.
\]
The squared-error term decomposes as
\[
    \sum_{i\in I_b}(v_b-\eta_i)^2
    =
    w_b(v_b-a_b)^2+
    \sum_{i\in I_b}(\eta_i-a_b)^2.
\]
The second term is independent of $v_b$. Moreover, all within-bin differences vanish, leaving
\[
    \sum_{i=1}^{n-1}|\xi_{i+1}-\xi_i|
    =\sum_{b=1}^{B-1}|v_{b+1}-v_b|.
\]
Thus the bin-constrained solution is $\widehat{\bm v}=\operatorname{wFLSA}(\bm a,\bm w,\lambda)$ in~\eqref{eq:grouped_weighted_flsa}, with $m=B$. Its value at each sample $i\in I_b$ in feature order is $\widehat v_b$. Grouping only identical values recovers the BP update in~\eqref{eq:block_proximal_flsa}; grouping distinct values imposes additional equality constraints.

\section{Experimental Details}
\label{app:experimental_details}

\subsection{Datasets and Their Generation}
\label{subsec:datasets_and_generation}
Table~\ref{tab:dataset_summary} summarizes the dataset sizes and sources, where $n$ and $d$ denote the number of samples and input features in the experimental data, respectively. The OpenML datasets~\citep{vanschoren2014openml} are identified by their source IDs, and \texttt{SUSY} was obtained from the UCI Machine Learning Repository~\citep{misc_susy_279}. None of the datasets used in our experiments contain missing values. For the Amazon review and molecular datasets, we constructed the feature representations as described below.

\begin{table}[htbp]
    \centering
    \caption{Dataset sizes and sources}
    \label{tab:dataset_summary}
    \begin{tabular}{lrrl}
    \toprule
        Dataset & $n$ & $d$ & Source \\
        \midrule
        \texttt{amazon\_rating\_Books} & 300,000 & 20,000 & Amazon Reviews 2023 \\
        \texttt{amazon\_rating\_Electronics} & 300,000 & 20,000 & Amazon Reviews 2023 \\
        \texttt{bates\_regr\_20} & 5,100,000 & 20 & \href{https://www.openml.org/d/45655}{OpenML 45655} \\
        \texttt{chen\_10} & 5,100,000 & 60 & \href{https://www.openml.org/d/35671}{OpenML 35671} \\
        \texttt{click} & 1,000,000 & 11 & \href{https://www.openml.org/d/45556}{OpenML 45556} \\
        \texttt{cpu\_small} & 1,000,000 & 12 & \href{https://www.openml.org/d/1202}{OpenML 1202} \\
        \texttt{heart-statlog} & 1,000,000 & 13 & \href{https://www.openml.org/d/267}{OpenML 267} \\
        \texttt{hepatitis} & 1,000,000 & 19 & \href{https://www.openml.org/d/269}{OpenML 269} \\
        \texttt{labor} & 1,000,000 & 21 & \href{https://www.openml.org/d/246}{OpenML 246} \\
        \texttt{PCQM4Mv2} & 300,000 & 16,384 & \href{https://ogb.stanford.edu/docs/lsc/pcqm4mv2/}{OGB-LSC} \\
        \texttt{superconductivity} & 21,263 & 81 & \href{https://www.openml.org/d/44964}{OpenML 44964} \\
        \texttt{SUSY} & 5,000,000 & 18 & \href{https://archive.ics.uci.edu/dataset/279/susy}{UCI SUSY} \\
        \bottomrule
    \end{tabular}
\end{table}

\paragraph{Amazon review datasets.}
We constructed \texttt{amazon\_rating\_Books} and \texttt{amazon\_rating\_Electronics} from the Books and Electronics categories of Amazon Reviews 2023~\citep{hou2026bridging}. For each category, we sampled 300,000 reviews and used the review ratings as regression targets. We transformed the review text into term frequency--inverse document frequency (TF-IDF) features using scikit-learn's \texttt{TfidfVectorizer}, with \texttt{stop\_words=`english'}, \texttt{min\_df=5}, \texttt{max\_df=0.9}, and \texttt{max\_features=20000}. Specifically, we excluded English stop words and retained terms appearing in at least five documents and in at most 90\% of all documents. Among the remaining terms, we selected the 20,000 most frequent terms by total occurrence count across the corpus, yielding 20,000 input dimensions for each dataset.

\paragraph{Molecular dataset.}
We constructed a molecular regression dataset from PCQM4Mv2, part of the Open Graph Benchmark Large-Scale Challenge (OGB-LSC)~\citep{hu2021ogblsc}. The prediction target is the molecular HOMO--LUMO energy gap. We accessed the data using the Python class \texttt{ogb.lsc.PCQM4Mv2Dataset} and converted the SMILES strings into Morgan fingerprints using RDKit~\citep{rdkit}. The resulting dataset contains 300,000 molecules, each represented by a 16,384-dimensional fingerprint.

\subsection{ADMM Implementation}
\label{subsec:admm_implementation}
We implemented the ADMM algorithm of~\citet{chu2013} with $\rho=L$. As discussed in Section~\ref{sec:problem_setting_and_existing_methods}, ADMM requires solving a loss-dependent subproblem. For the auxiliary-variable update, this takes the form
\begin{equation}
    \minimize{\bm w\in\mbr^n}\ \phi(\bm w)
    =\mathcal L(d\bm w)+\frac{d\rho}{2}\|\bm w-\bm\gamma\|_2^2,
    \label{eq:admm_auxiliary_objective}
\end{equation}
where $\bm\gamma\in\mbr^n$ is computed from the current component contributions $\bm b_1,\ldots,\bm b_d$ and the ADMM dual variable and is held fixed throughout the inner solve. For the squared loss, we used the closed-form solution. For the logistic loss, we used gradient descent:
\begin{equation}
    \bm w^{(t+1)}=\bm w^{(t)}
    -\eta\left[d\nabla\mathcal L(d\bm w^{(t)})
    +d\rho(\bm w^{(t)}-\bm\gamma)\right],
    \qquad \eta=\frac{1}{d^2L+d\rho}.
    \label{eq:admm_auxiliary_gradient_step}
\end{equation}
At ADMM iteration $k$, the inner solve was initialized at $\bm w^{(0)}=\bm w^k$, with $\bm w^0=\bm 0$. We computed the relative objective decrease
\[
    r^{(t+1)}=
    \frac{\phi(\bm w^{(t)})-\phi(\bm w^{(t+1)})}
         {\phi(\bm w^{(t)})}
\]
and stopped when $r^{(t+1)}\le 10^{-4}$ or $t+1=1000$, setting $\bm w^{k+1}=\bm w^{(t+1)}$. If $r^{(t+1)}<-10^{-4}$, we instead rejected the last step and set $\bm w^{k+1}=\bm w^{(t)}$.

\subsection{Evaluating Component Functions at Unseen Inputs}
\label{subsec:prediction_unseen}
Using the distinct values $q_{r,j}$ and map $r_j$ from Section~\ref{sec:problem_setting_and_existing_methods}, Algorithm~\ref{alg:approx} returns $\beta_{r,j}^K$ directly at each distinct observed value. The fitted contribution at sample $i$ is $(H_j\bm\beta_j^K)_i=\beta_{r_j(i),j}^K$. To define the component function at values not observed in the training data, we use the observed inputs to component $j$ as the right endpoints of the intervals. With $q_{0,j}=-\infty$, the estimated component function is
\[
    \widehat f_j(x)=
    \begin{cases}
        \beta_{r,j}^K, & q_{r-1,j}<x\le q_{r,j},\quad r=1,\ldots,m_j,\\
        \beta_{m_j,j}^K, & x>q_{m_j,j}.
    \end{cases}
\]
The additive model output for a new sample $\bm x\in\mbr^d$ is then
\[
    \widehat f(\bm x)=\sum_{j=1}^d\widehat f_j(x_j).
\]
Thus each interval $(q_{r-1,j},q_{r,j}]$ is assigned the estimated component value at its right endpoint $q_{r,j}$. Below the smallest observed input to that component, the component function takes the value $\beta_{1,j}^K$; above the largest, it takes the value $\beta_{m_j,j}^K$. When $m_j=1$, the component function is constant on $\mbr$.

\end{document}